\documentclass{article}

\usepackage[dblblindworkshop,final]{{neurips_2026}}
\workshoptitle{{SLMs for Agentic Systems, Paris, France, 2026}}

\usepackage[utf8]{inputenc}
\usepackage[T1]{fontenc}
\usepackage{url}
\usepackage{comment}
\usepackage{booktabs}
\usepackage{amsfonts}
\usepackage{amsmath}
\usepackage{nicefrac}
\usepackage{microtype}
\usepackage{xcolor}
\usepackage{graphicx}
\usepackage[hidelinks]{hyperref}

\title{Small Language Models as Autonomous Operational Agents}

\author{%
    Ahmed Elmokashfi \\
    Amazon Web Services (AWS) \\
    \texttt{rahelmok@amazon.com} \\
    \And
    Usama Ahmed \\
    Amazon Web Services (AWS) \\
    \texttt{ahmusama@amazon.com} \\
  }
\begin{document}

\maketitle

\begin{abstract}
Small language models are usually cast as executors inside agentic systems:
they call tools, follow procedures, and defer anything hard to a frontier
model. We ask whether an 8B model can instead hold the \emph{planning} role in
a production incident-response pipeline, for a domain absent from public
pretraining corpora. Our method combines continued pretraining over roughly
100{,}000 internal domain documents with Reinforcement Learning with Verifiable
Rewards (RLVR) via GRPO against a reference-grounded judge, preceded by a
diagnostic establishing that reward, rather than further imitation, is the
instrument the model's deficit calls for: across 337
incident reports the domain-adapted model's deficit tracks how much it must
infer rather than what it knows, and its shortfalls are failures of precision
rather than direction. Trained on 9{,}400 expert trajectories and evaluated as
the planner in a live workflow over 160 paired incidents, the model raises mean
end-to-end quality from 5.72 to 6.53 out of 10 ($p = 1.1\times10^{-5}$) and
lifts the share of incidents clearing the actionable bar from 37\% to 60\%. A planner ablation over 561 incidents postdating the
training cutoff detects no difference between the 8B model, invoked once with
retrieval withheld, and a retrieval-augmented frontier planner on cause
identification and next-action accuracy ($p = 0.073$ and $p = 0.628$); these
tests bound a difference rather than establish equivalence. Stratification
localizes the
residual deficit to one operation --- resolving an aggregate descriptor into
the elements it currently contains --- which is dynamic state that does not
belong in model weights. Our run settles at a KL divergence of ${\sim}0.10$ without degenerating.%: when the
%reference policy cannot produce the target output at all, drift is the
%learning.
\end{abstract}

% =====================================================================
\section{Introduction}
% =====================================================================

Operational domains at scale run on expert diagnostic reasoning. A senior
engineer confronted with a degraded system does not execute a fixed checklist;
they form a hypothesis, choose the cheapest measurement that discriminates
between competing explanations, and branch on the result. That capability takes
months to acquire, is lost continuously to workforce attrition, and varies
across practitioners. The same is true of medical triage, incident response,
and compliance review.

Frontier-model agents can approximate this reasoning, but applying them to a
domain outside their pretraining distribution remains awkward. A production
agentic pipeline chains context fetching, knowledge-base lookup, skills
loading, planning, tool calls, and synthesis --- accumulating to tens or even
hundreds of model invocations per incident. Cost scales with call count,
latency accumulates, every stage is a failure mode, and the arrangement
presumes connectivity to an external API, which rules out edge deployment,
air-gapped environments, and settings where incident data cannot leave the
operator's boundary. Small language models invert each of these properties. The
open question is whether an SLM can carry a multi-step agentic task itself, or
whether it is confined to executing procedures that something larger wrote.

We investigate this in an out-of-distribution operational domain --- network
incident troubleshooting --- combining continued pretraining, which instills
domain knowledge, with RLVR, which reinforces troubleshooting planning
procedures. Because the second stage is expensive and only sometimes
appropriate, we treat the choice to apply it as an empirical question and
answer it before training (\S\ref{sec:rlvr-motivation}). Reinforcement can
sharpen behaviour a model already produces intermittently; it cannot install
knowledge the model lacks, and distinguishing those two situations turns out to
be measurable. Recent work has established that RLVR need not be restricted to
domains with binary checkable answers~\citep{gunjal2025rubricsrewardsreinforcementlearning,softsverl2026,su2026bridge},
and our reward design builds on that line. But all of it evaluates on static
benchmarks with single-turn outputs, and none reports how training-time policy
drift relates to deployment quality --- the gap that turns out to matter most
once the paradigm meets a live system.

\paragraph{Contributions.}
\begin{enumerate}\itemsep1pt
\item \textbf{A readiness diagnostic for RLVR} that separates a knowledge
deficit from an application deficit before training, over 337 internal
incident reports (\S\ref{sec:rlvr-motivation}).
\item \textbf{Production-validated RLVR for agentic planning}: as the planning
step of a live incident-response workflow over 160 paired incidents, the
trained 8B model raises mean quality from 5.72 to 6.53 out of 10 and lifts the
share of incidents clearing the actionable bar from 37\% to 60\%
(\S\ref{sec:eval}).
\item \textbf{Retrieval-free planning at 8B}: over 561 incidents postdating
the training cutoff, we detect no difference between the model with retrieval
withheld and a retrieval-augmented frontier planner on either primary axis,
and stratification localizes its residual deficit to entity resolution rather
than reasoning (\S\ref{sec:ablation}).
\item \textbf{A training-dynamics account for novel output formats}, arguing
that KL magnitude is not a safety signal when the reference policy cannot
produce the target format at all (\S\ref{sec:dynamics}).
\end{enumerate}

% =====================================================================
\section{Related Work}
% =====================================================================

{\bf Domain adaptation and SLM agents.}
Continued pretraining on domain corpora is the standard method for specializing
general-purpose LLMs~\citep{gururangan2020}, and \citet{yang2025synthetic} show narrow
corpora suffice when augmented with synthetic diversity; our first stage
(\S\ref{sec:da}) follows this recipe. Work on small models as agents has
concentrated on tool use --- teaching compact models to emit well-formed API
calls~\citep{schick23nips,liu2025toolace} --- and on routing architectures that
defer difficult inputs to a larger model~\citep{varangotreille2026routing}, with a recent
position paper arguing SLMs are inherently better suited to repetitive agentic
invocations~\citep{belcak2025small}. Closer to our setting, a line of work
already treats compact models as planners rather than executors.
\citet{pmc2024} decompose constrained tasks hierarchically across
collaborating agents and report that an 8B model can serve as the planning
core; \citet{preact2025} fine-tune smaller models to emit multi-step plans
that are refined after each tool result; and \citet{wireless2026} reach a
conclusion opposite to ours in a neighbouring domain, externalizing domain
knowledge into verifiable tools rather than model parameters. Our contribution
is therefore neither the idea of an SLM planner nor the claim that
internalizing domain knowledge is always preferable. It is an evaluation of
one such planner inside a production incident-response workflow, and a
boundary on what is worth internalizing: stable troubleshooting knowledge
transfers into weights, while the entity mapping of \S\ref{sec:ablation} does
not. Our planner also emits a complete plan in one pass rather than revising
it after each observation, which \S\ref{sec:eval} identifies as a limitation
on cascading failures.

{\bf RLVR beyond binary verification.}
DeepSeek-R1~\citep{deepseekr1} established RLVR for domains with binary
checkable ground truth. Later work extends it to soft rewards through
rubrics~\citep{gunjal2025rubricsrewardsreinforcementlearning}, atomic requirement checklists that also exhibit
reward inflation under self-verification~\citep{softsverl2026}, cross-domain
generative verifiers~\citep{su2026bridge}, and rubric
anchoring~\citep{rubricanchors2025}; orthogonally, GRPO~\citep{deepseekmath}
has been extended to multi-turn settings with turn-level credit
assignment~\citep{multiturngrpo2025,scgrpo2026}. All target static benchmarks
with single-turn outputs. We differ in two ways: our output is a structured
multi-step plan scored holistically rather than per step, and deployment
surfaces training dynamics (\S\ref{sec:dynamics}) that benchmark evaluation
cannot reveal, including a stable operating point at a KL divergence
conventional heuristics would reject. Appendix~\ref{app:positioning} positions
this work against the three closest of these papers point by point.

% =====================================================================
\section{Method}
% =====================================================================

\subsection{Task formulation}

The model receives a natural-language incident description and emits a
structured JSON investigation trajectory in one inference pass. Each step
contains four fields: a \textit{reasoning} field stating the diagnostic
hypothesis under test, the \textit{diagnostic tool} selected to test it, the
\textit{anticipated observation}, and a \textit{branching decision}
conditioned on what is actually observed. Downstream tool-calling agents
execute the plan step by step.

This requires two capabilities a general-purpose LLM lacks. The model must
\textit{know} the domain --- internal system names, tool APIs, failure-mode
signatures, escalation protocols --- none of which appear in public pretraining
corpora, which domain adaptation (\S\ref{sec:da}) supplies. It must also
\textit{reason} over that knowledge, since a model that knows every runbook by
heart may still investigate in the wrong order or miss a mandatory safety
check; RLVR (\S\ref{sec:rlvr}) closes that second gap. Structured output serves
both stages: it decouples planning from execution, makes a plan auditable
before any action is taken, and renders format itself partially verifiable,
which the reward exploits.

\subsection{Domain adaptation}
\label{sec:da}

We start from Qwen3-8B~\citep{qwen3}, an 8.2B-parameter dense transformer, and
run full-parameter continued pretraining over approximately 100{,}000 domain
records --- about 500M tokens drawn from internal wikis, incident reports, and
code repositories --- for roughly 19.5 hours. Training and evaluation loss
converge closely, which is consistent with fit rather than memorization
though it does not establish the absence of memorization.
Appendix~\ref{app:da} gives the collection pipeline and configuration.

The resulting model internalizes system vocabulary, tooling names, and
failure-mode structure, answering factual domain questions at an 82\%
non-wrong rate over 1{,}500 questions. Asked instead to reason about
operational issues, it produces a helpful answer --- one listing correct
troubleshooting steps together with the diagnostic tools needed --- in only
32\% of 300 cases. Knowledge transferred; the ability to act on it did not.
These two rates establish that a gap exists but do not locate it, since the
benchmarks differ in both format and difficulty. The argument of
\S\ref{sec:rlvr-motivation} rests instead on the rubric-scored comparison,
where both families are drawn from one incident corpus and scored by one
instrument, so the gap there is attributable to inference demand alone.

\subsection{Does the domain-adapted model know enough to reinforce?}
\label{sec:rlvr-motivation}

RLVR is worth applying only to a model that already holds the relevant
knowledge and fails at applying it: reward can sharpen behaviour a model
produces intermittently, but cannot install knowledge it lacks. To establish
which case we were in, we built two benchmark families from the same corpus of
337 internal incident reports. \emph{Writing} items give the model the
incident's facts and ask for an operational artifact; \emph{troubleshooting}
items give it raw observations, alarms, and response timelines, and require it
to work out what happened and what to do. Both demand domain knowledge the
model must supply itself and differ only in whether the incident's facts are
given. These two families involve five task subtypes. Three writing tasks: executive summary, operational runbook and improvement recommendations; and two troubleshooting tasks: diagnosis from observations and timeline review/process improvement. Each item carries an expert-written rubric whose criteria a judge marks
satisfied, partially satisfied, or unmet; Appendix~\ref{app:diag} gives the
full protocol and the per-subtype scores.

The model reaches 60.2\% on writing against 46.2\% on troubleshooting, and
writing is stronger on 73\% of individual incidents. The informative pattern is
\emph{within} that gap. Ordering the five subtypes by how much the model must
work out for itself --- summaries compress supplied facts, runbooks generalize
a scenario into a procedure, recommendations judge what should have been done
differently, and troubleshooting derives the facts at all --- produces a
gradient that runs continuously across the two families rather than between
them: the spread within writing is 19 points, while the step from the hardest
writing subtype to the easiest troubleshooting subtype is under 3
(Table~\ref{tab:inference-gradient} in Appendix~\ref{app:diag}). Difficulty
therefore does not track task family, output format, or rubric style, all of
which change at that boundary; it tracks inference demand, which varies
smoothly across it.

This identifies the deficit as one of application rather than knowledge, which
is the condition under which reward, rather than further imitation, is the
instrument to reach for. Two further conditions hold. Reward is reachable rather than sparse: 67.9\% of
troubleshooting criteria earn at least partial credit. And the residual failure
is verifiable --- answers fall short on precision rather than direction, with
59\% of partially satisfied criteria marked down for omitting a specific value,
threshold, or component against 1\% for addressing the wrong aspect. Whether a
plan names a threshold, and whether that threshold is correct, can be checked
mechanically in a way the quality of its reasoning cannot.

Two properties of this setting bear on the choice of reinforcement over
supervised imitation. Our reward credits alternative investigation orders that
reach the same mandatory decision points, and the deficit above lies in
precision rather than direction. Neither is expressible by a likelihood
objective over single reference trajectories, which maximizes agreement with
one ordering and weights every token of it alike. We do not, however, measure
how much of the production gain of \S\ref{sec:eval} supervised specialization
on the same trajectories would recover. Within training the format component
is separable from the rest: the gate is capped at 0.25 and saturates within the
first 9\% of steps, after which all reward improvement is in the judge score,
raw 0.52 to 0.73.

\subsection{RLVR training}
\label{sec:rlvr}

\paragraph{Data and optimization.} We reconstructed 9{,}400 expert
trajectories from resolved incidents and operational runbooks using a
frontier-model agent with read access to the relevant diagnostic systems, then
reviewed and corrected them with human domain experts. Two problems dominated
this work: many resolved incidents record the outcome but not the diagnostic
chain that produced it, and branching coverage requires deliberately seeking
out edge-case paths that rarely appear in resolved tickets. We optimize with
Group Relative Policy Optimization (GRPO)~\citep{deepseekmath}, group size 8,
a cosine learning-rate schedule, and a KL penalty against the domain-adapted
reference policy. GRPO is preferable to PPO~\citep{ppo} here because it
eliminates the critic network, and because group-relative advantage suits a
task with multiple valid solutions: when several sampled trajectories
investigate an incident in different but equally sound orders, group-relative
scoring assigns them comparable advantage instead of forcing a value function
to treat one ordering as canonical.

\paragraph{Reward.} Our reward differs from the literature in what it is
grounded against. Rubrics as Rewards applies domain-generic rubrics uniformly;
Soft-SVeRL decomposes each prompt into atomic requirements without reference to
any solution. Ours is \emph{reference-grounded}: Claude Sonnet 4.5 scores
each generated trajectory against an expert reference trajectory for the same
incident. This is what makes partial credit meaningful in an agentic setting.
An alternative investigation order reaching the same mandatory decision points
is credited, while one that skips a mandatory check or violates a safety
constraint is penalized --- and the judge can tell the difference only because
it can see what a correct trajectory for \emph{this} incident looks like. A
format compliance gate worth 0.25 points bootstraps structured output, and a
judge reward worth up to 1.0 points scores seven weighted dimensions,
listed with their criteria in Appendix~\ref{app:reward} and weighted so that
process-quality dimensions carry more than content-recall dimensions, because content is what domain adaptation
already installed. Raw judge scores are shaped as
\begin{equation}
r_{\text{judge}} = \max\!\left(0,\ \frac{s_{\text{raw}} - 0.4}{0.6}\right),
\end{equation}
which discards the bottom 40\% of the judge's range --- trajectories with no
usable structure --- and rescales the remainder. The practical ceiling is
approximately 0.80 rather than 1.0, which is principled rather than a
calibration failure: the dimensions are in tension, and expert references do
not simultaneously maximize all of them either, since a conciseness-maximizing
plan is not an order-optimal plan.

% =====================================================================
\section{Training Dynamics and What KL Measures}
\label{sec:dynamics}
% =====================================================================

We train for one epoch on the full dataset, monitoring judge reward, KL
divergence, completion length, and format compliance. Three phases emerge, we present the plots and per-phase detail in Appendix~\ref{app:dynamics}. \emph{Format
discovery} consumes the first ${\sim}9\%$ of steps, during which judge reward
stays near zero while format compliance saturates: the domain-adapted policy
generates free text, but training requires structured JSON. \emph{Content
learning} follows to roughly epoch 0.50, with judge reward climbing from 0.20
to 0.55 shaped (0.52 to 0.73 raw). \emph{Plateau} holds thereafter at 0.55
shaped --- 91\% of the expert ceiling --- with KL stable near 0.10 and none of
the runaway length growth characteristic of verbosity reward hacking. The
plateau is not training failure: per-example performance is strongly bimodal,
scoring $\geq$0.7 on 68\% of examples and $\leq$0.2 on 14\%, so the ceiling is
set by coverage gaps rather than by an inability to learn patterns that are
present. %More epochs cannot close that gap; only more data can.

Our run stabilizes at a KL of $0.10$ against the domain-adapted reference,
five times the $0.02$ monitoring threshold we set going in. That threshold
was conservative by construction: values of this order come from per-update
trust-region practice, which bounds the divergence between consecutive policy
iterates, whereas reference-KL accumulates over an entire run and is governed
by no comparable convention. By our own trigger the model should have been
degenerate. It is not: evaluated on 160 paired production incidents in the
next section, it outperforms the reference policy by a wide margin. We read
the large KL not as pathological drift but as evidence that the model
acquired a capability the reference policy did not have, since moving from
knowledge retrieval to procedural planning requires reorganizing the output
distribution. The generalizable claim
is that KL measures distance from the reference policy, not from quality:
when that policy cannot produce the target output at all, large KL is a
necessary condition for successful training rather than a warning sign, and
no fixed threshold on its magnitude is informative. What matters is the joint
trajectory of KL and reward. Both rising indicates learning; KL rising
against flat or falling reward indicates collapse.

\begin{comment}
That final KL of 0.10 exceeds conventional RL training stability thresholds by
$5\times$, so by standard heuristics this model should be degenerate. It is
not: evaluated on 160 paired production incidents in the next section, it
outperforms the reference policy by a wide margin. We read the large KL not as
pathological drift but as evidence that the model acquired a capability the
reference policy did not have, since moving from knowledge retrieval to
procedural planning requires reorganizing the output distribution --- which is
exactly what KL measures. The generalizable claim is that KL measures distance
from the reference policy, not from quality: when that policy cannot
produce the target output at all, large KL is a necessary condition for
successful training rather than a warning sign, and the informative signal is
the joint trajectory of KL and reward. Both rising indicates learning; KL
rising against flat or falling reward indicates collapse.
\end{comment}
% =====================================================================
\section{Production Evaluation}
\label{sec:eval}
% =====================================================================
To test whether offline reward translates into deployment quality, we
integrated the trained model into a production incident-response workflow as
its \emph{planning} step: it receives parsed incident context and produces a
data-gathering plan specifying which telemetry sources to query, with what
parameters, over what time windows. Downstream agents execute the plan using 20
operational tools and feed results to a frontier-model synthesis step that
writes the final analysis. Because all variants share that downstream
pipeline, differences in end-to-end quality trace to plan quality alone. We
evaluate on
160 real resolved incidents spanning multiple network infrastructure types,
each run with both the RLVR-trained model and the domain-adapted baseline as
planner, which pairs the comparison and controls for incident difficulty. An
LLM evaluator, Claude Opus 5, scores each final synthesis from 1 to 10 against the
actual resolution, assessing problem identification, root cause, status
assessment, actionability, and absence of fabricated entities. The reward
judge of \S\ref{sec:rlvr} is therefore not the evaluator, and the evaluator
does not score plans directly: it scores the synthesis produced downstream
from executed tool results. The 160 incidents are held out from both the
pretraining corpus and trajectory construction. We report no human
calibration of the 7 and 8 thresholds, so those labels rest on the
evaluator's judgement rather than on expert assessment.

\begin{table}[t]
\centering\small
\caption{End-to-end production quality on 160 paired incidents, scored 1--10
against actual resolutions.}
\label{tab:production}
\begin{tabular}{lccc}
\toprule
 & Mean & $\geq 7$ & $\geq 8$ \\
\midrule
DA baseline & 5.72 & 36.9\% & 20.0\% \\
\textbf{RLVR model} & \textbf{6.53} & \textbf{60.0\%} & \textbf{43.8\%} \\
\bottomrule
\end{tabular}
\end{table}

The trained model improves mean score by 0.81 points (Wilcoxon signed-rank
$p = 1.1\times10^{-5}$, rank-biserial $r = 0.43$; Table~\ref{tab:production}).
At the $\geq$7 bar --- above which plans are
actionable without human correction --- it covers 60\% of incidents against
37\% for the baseline, and at $\geq$8, where plans match expert quality, the
gap widens to 24 points. Head-to-head it wins 61\% of incidents, ties 13\%,
and loses 26\%. The advantage is non-linear across thresholds: for $\geq$5
the gap is only 6 points, since both models handle straightforward incidents
adequately, and it peaks at $\geq$8. RLVR's benefit is concentrated in
enabling high-quality plans rather than in marginally improving poor ones.
Offline reward predicted this ranking correctly, which is not guaranteed:
reward hacking can produce offline scores that do not transfer. Our
reference-grounded judge appears well calibrated, plausibly because it
evaluates substantive correctness rather than surface plausibility.

{\bf Deployment safeguards and data handling.}
All diagnostic tools exposed to the planner are read-only; the system just produces
recommendations. 
Incident data processed by external models is handled under existing
internal data-handling authorization and access controls. We report no
measured latency, cost, or memory, and the deployed pipeline retains a
frontier model for synthesis, so these results do not describe a fully local
system.

{\bf Where it fails.}
The trained model scores below 7 on 40\% of incidents, and the failures are
not uniformly distributed. Multi-system cascading failures dominate: the causal
chain spans more infrastructure layers than any single training trajectory
demonstrates, so the model investigates one layer correctly without tracing
cross-layer causation. Training-distribution gaps follow, which yield to
targeted data augmentation. Two smaller categories are more instructive.
Monitor-and-wait incidents are cases where the correct action is inaction, and
no dimension of our reward credits correctly declining to investigate, so the
model always produces a plan; missing organizational context covers resolutions
depending on facts absent from the incident record. The lesson is to separate
model limitations, task limitations, and reward-design limitations: the third is
a systematic blind spot of any reward built around positive action, and
practitioners should audit whether their reward has a path to full score for
every valid behaviour, inaction included. Appendix~\ref{app:failures} gives the
category shares and the score distribution.

% =====================================================================
\section{Planner Ablation Against a Frontier Model}
\label{sec:ablation}
% =====================================================================

We ran the deployed pipeline in two configurations over the same incidents,
varying only the planner. The \emph{frontier} planner is a frontier model with
access to operational runbooks, a systems knowledge base, and several planning
calls; the \emph{SLM} planner is the 8B model of \S\ref{sec:rlvr}, invoked once
with retrieval withheld by design: the ablation asks how far fine-tuning can
substitute for retrieval and frontier-scale planning. Telemetry agents, their tools, and the synthesis stage are identical
across configurations, which we verified by inventory diff
(Appendix~\ref{app:ablation}). All 561 evaluation
incidents postdate the training cutoff, making this a temporal holdout at the
incident level: the SLM may transfer failure modes and remediation patterns
from historical incidents but cannot have observed these incidents or their
resolutions. Scoring uses the same evaluator as \S\ref{sec:eval} but a
per-axis rubric rather than a single score: each axis below is judged as a
binary outcome against the documented resolution, and the head-to-head verdict
is recomputed from those judgements (Appendix~\ref{app:ablation}). Paired
differences are tested
by exact McNemar; a provenance-blinded second judge reproduced the ordering at
$\kappa = 0.672$.

{\bf Withholding retrieval produces no statistically detectable
degradation on the primary axes.}
Exact cause identification is 15.3\% for the SLM planner against 19.1\% for the
frontier planner ($p = 0.073$); next-action accuracy is 16.6\% and 17.8\%
($p = 0.628$). Head-to-head, the SLM wins 26.4\% of incidents, the frontier
planner wins 34.0\%, and 39.6\% tie. We do not read failure to reject as
equivalence --- the sample bounds the difference we could detect --- but the
aggregate null motivates asking where the systems diverge.

{\bf The SLM deficit concentrates in under-specified incidents.}
Performance separates sharply according to whether the incident record names a
network element (Table~\ref{tab:scope}). When an element is named, the two
planners are similar on both primary axes and the SLM contradicts the
documented human conclusion less often. When the incident is specified only by
an endpoint pair or a logical grouping, the SLM's contradiction rate rises
roughly fivefold and its next-action accuracy falls substantially.

\begin{table}[t]
\centering\small
\caption{Ablation over 561 held-out incidents, stratified by whether the record
names a network element (11\% non-conforming residual omitted). Cells are
SLM\,/\,frontier, in percent; head-to-head remainders are ties. $^{*}$is the
only primary-axis difference reaching significance ($p = 0.007$).}
\label{tab:scope}
\begin{tabular}{@{}lccccc@{}}
\toprule
Incident scope & Share & Cause & Next action & Contradicts & Head-to-head \\
\midrule
Element-scoped  & 68\% & 18.1 / 20.4 & \textbf{20.4} / 18.3
                & \textbf{7.6} / 10.2 & 30.9 / 32.2 \\
Grouping-scoped & 21\% & 11.9 / 15.3 & 7.6 / \textbf{19.5}$^{*}$
                & 38.1 / \textbf{16.1} & 15.3 / \textbf{39.0} \\
\bottomrule
\end{tabular}
\end{table}

Inspecting these failures reveals a consistent mechanism. Without an element
identifier, the SLM must resolve an aggregate descriptor into the elements to
which subsequent telemetry queries should be directed, and without retrieval it
frequently selects the wrong ones. Downstream agents then surface telemetry
from an unrelated element, after which synthesis reasons coherently about the
wrong subject. The missing operation is therefore not a troubleshooting
inference but an inventory lookup: mapping a logical or aggregate descriptor to
its current constituents. That mapping changes as the network changes, which
makes it poorly suited to encoding in model weights, and it is precisely what
the systems knowledge base supplies to the frontier planner.

The two planners are consequently close in aggregate but not interchangeable.
The SLM's characteristic strength is scope discipline: given an element-local
symptom it keeps the investigation local rather than embedding it in an
unsupported network-wide narrative, and it can correctly recommend no action for
self-clearing incidents. Its characteristic failure is the mirror image, and the
frontier planner is more robust to specification uncertainty because retrieval
supplies the context needed to resolve groupings into entities; it also retains
advantages on two secondary axes under stratification
(Appendix~\ref{app:ablation}). The boundary is therefore not one of model scale
but of what can usefully be internalized: the 8B planner transfers stable
troubleshooting knowledge --- failure modes, diagnostic strategies, remediation
patterns --- with no retrieval infrastructure, while its deficit is confined to
a frequently changing entity mapping that should not live in model weights at
all. This argues for a targeted hybrid rather than a larger planner: keep the 8B
model for planning and invoke retrieval only for entity resolution.

% =====================================================================
\section{Conclusion}
% =====================================================================

An 8B model can hold the planning role in a production incident-response
pipeline for a domain it never saw in pretraining, with two qualifications we
expect to generalize. First, the sequence matters more than either stage.
Continued pretraining installed the domain but not the ability to act in it ---
82\% on factual questions against 32\% helpful troubleshooting guidance --- and
RLVR closed the second gap, not the first. The diagnostic told us in advance which gap was
available, because the failures were of precision rather than direction. Second, the boundary we hit was not about model
scale: with retrieval withheld we detect no difference between the 8B planner
and a retrieval-augmented frontier planner on either primary axis across 561
held-out incidents, and where
it fails it fails on one operation --- mapping an aggregate descriptor to the
elements it currently contains --- which changes as the network changes.

Four limitations bound these claims. All results come from one operational
domain, so the transfer argument rests on the method's structure rather than on
evidence; Appendix~\ref{app:transfer} sets out the conditions we believe a
domain must meet. The ablation result is a failure to reject, not a
demonstration of equivalence. Quality is scored throughout by LLM judges
against documented human resolutions, with no human calibration of the
thresholds we call actionable and expert-quality. We also do not measure what
supervised fine-tuning on the same trajectories would recover, so the gain
over the domain-adapted baseline is not attributed to reinforcement
specifically. And the model still falls below the actionable bar on 40\% of
incidents, dominated by multi-system cascades: a coverage deficit rather than a
capability one, and the case for specialized planners over adjacent
subsystems.

\bibliographystyle{plainnat}
\bibliography{refs}

% =====================================================================
\appendix
% =====================================================================

\section{Domain adaptation: corpus and training configuration}
\label{app:da}

A multi-source pipeline collected O(100{,}000) training records --- about 500M
tokens under the Qwen tokenizer --- from internal wikis, incident reports, and
code repositories. The code-documentation path is worth describing: source
packages were cloned, statically analyzed for interfaces and error-handling
patterns, then fed to an orchestrated generation session that produced
structured handbook documents, each validated against the actual codebase
before inclusion.

We performed full-parameter continued pretraining on a single
\texttt{ml.p4de.24xlarge} instance with ZeRO-2 sharding for approximately 19.5
hours, covering 2 epochs. The model reached 90.10\% training accuracy at a
final loss of 0.4205, with evaluation closely matching at 89.01\% accuracy and
0.48 loss. The narrow train--eval gap is consistent with the corpus being absorbed
rather than memorized, but does not by itself establish that.

Two evaluations characterize the resulting model. On a benchmark of 1{,}500
domain-specific factual questions it achieves an 82\% non-wrong rate. On a
separate benchmark of 300 questions asking for troubleshooting guidance, it
produces a helpful answer (i.e. listing correct troubleshooting steps
together with the diagnostic tools needed) in only 32\% of cases. This split
is what motivated the readiness diagnostic of \S\ref{sec:rlvr-motivation}.

\section{Readiness diagnostic: protocol and supporting evidence}
\label{app:diag}

\paragraph{Construction.} Both benchmark families are built from the same
corpus of 337 internal network incident reports, which keeps domain and
difficulty distribution fixed across the comparison. \emph{Writing} items
supply the incident's facts and request an operational artifact;
\emph{troubleshooting} items supply raw observations, alarms, and response
timelines, and require the model to infer what happened. The families are
therefore matched on knowledge demand and differ in inference demand.

\paragraph{Knowledge is genuinely required.} Only 5\% of writing criteria can
be satisfied by restating the prompt, and 51\% require content largely absent
from it. Neither family can be answered by paraphrase.

\paragraph{Scoring.} Every item carries an expert-written rubric of criteria,
each naming one specific point a correct answer must make. A judge model marks
each criterion satisfied, partially satisfied, or unmet, treating vague content
as unmet. An item scores the fraction of criteria satisfied, with half credit
for partial.

\begin{table}[h]
  \centering\small
  \caption{Rubric score by subtype, ordered by how much the model must infer.
  Domain knowledge is required throughout; only the availability of the
  incident's facts varies. The ordering runs continuously across the two task
  families rather than between them.}
  \label{tab:inference-gradient}
  \begin{tabular}{llrr}
    \toprule
    Task & Subtype & $n$ & Score \\
    \midrule
    Writing         & Executive summary                       & 318 & $69.2\%$ \\
    Writing         & Operational runbook                     & 316 & $57.5\%$ \\
    Writing         & Improvement recommendations             & 205 & $50.2\%$ \\
    Troubleshooting & Diagnosis from observations             & 329 & $47.3\%$ \\
    Troubleshooting & Timeline review and process improvement & 324 & $45.0\%$ \\
    \bottomrule
  \end{tabular}
\end{table}

\paragraph{Reward reachability.} 67.9\% of troubleshooting criteria earn at
least partial credit, and the root cause is at least partially identified in
76.8\% of items. Exploration therefore begins from a signal rather than having
to discover one, which is a precondition for GRPO to make progress at all.

\paragraph{Failures are of precision, not direction.} Among partially
satisfied criteria, 59\% are marked down for omitting a specific value,
threshold, or component, against 1\% for addressing the wrong aspect. The
characteristic error is writing ``monitoring for hardware resource exhaustion
with alerts'' where the criterion requires ``SRAM and TCAM monitoring with
alerting at X\%.'' Whether a plan names a threshold, and whether that
threshold is correct, can be checked mechanically in a way the quality of its
reasoning cannot --- which makes this a tractable reward target, provided
credit is withheld unless the specific claim is right.

\section{Judge reward dimensions}
\label{app:reward}

\begin{table}[h]
\centering\small
\caption{Judge reward dimensions. Process-quality dimensions are weighted
above content-recall dimensions because domain adaptation already covers
content; RL signal is spent on what it cannot teach.}
\label{tab:reward}
\begin{tabular}{@{}llp{7.1cm}@{}}
\toprule
Dimension & Weight & Scoring criterion \\
\midrule
Investigation order    & 20\% & Are cheap, high-discrimination measurements taken first? \\
Triage precision       & 20\% & Is the initial severity and scope assessment correct? \\
Branch correctness     & 20\% & Are branching decisions conditioned on the right observations? \\
Reasoning quality      & 15\% & Does each step state a hypothesis the tool call can falsify? \\
Hard rule compliance   & 10\% & Are mandatory checks and safety constraints respected? \\
Remediation specificity& 10\% & Are recommended actions concrete enough to execute? \\
Conciseness            & 5\%  & Is the plan free of steps that cannot change the decision? \\
\bottomrule
\end{tabular}
\end{table}

Table~\ref{tab:reward} lists the dimensions and their weights. The format
compliance gate is worth a further 0.25 points, and its asymmetry is deliberate:
large enough to establish valid JSON quickly, small enough that a model cannot
coast on formatting, and enough to keep gradient signal alive while content
quality is still near zero. We validated the judge by having it score reworded
versions of the reference answers.

\section{Training dynamics: curves, per-phase detail, and stopping criterion}
\label{app:dynamics}

\begin{figure}[h]
\centering
\includegraphics[width=0.95\textwidth]{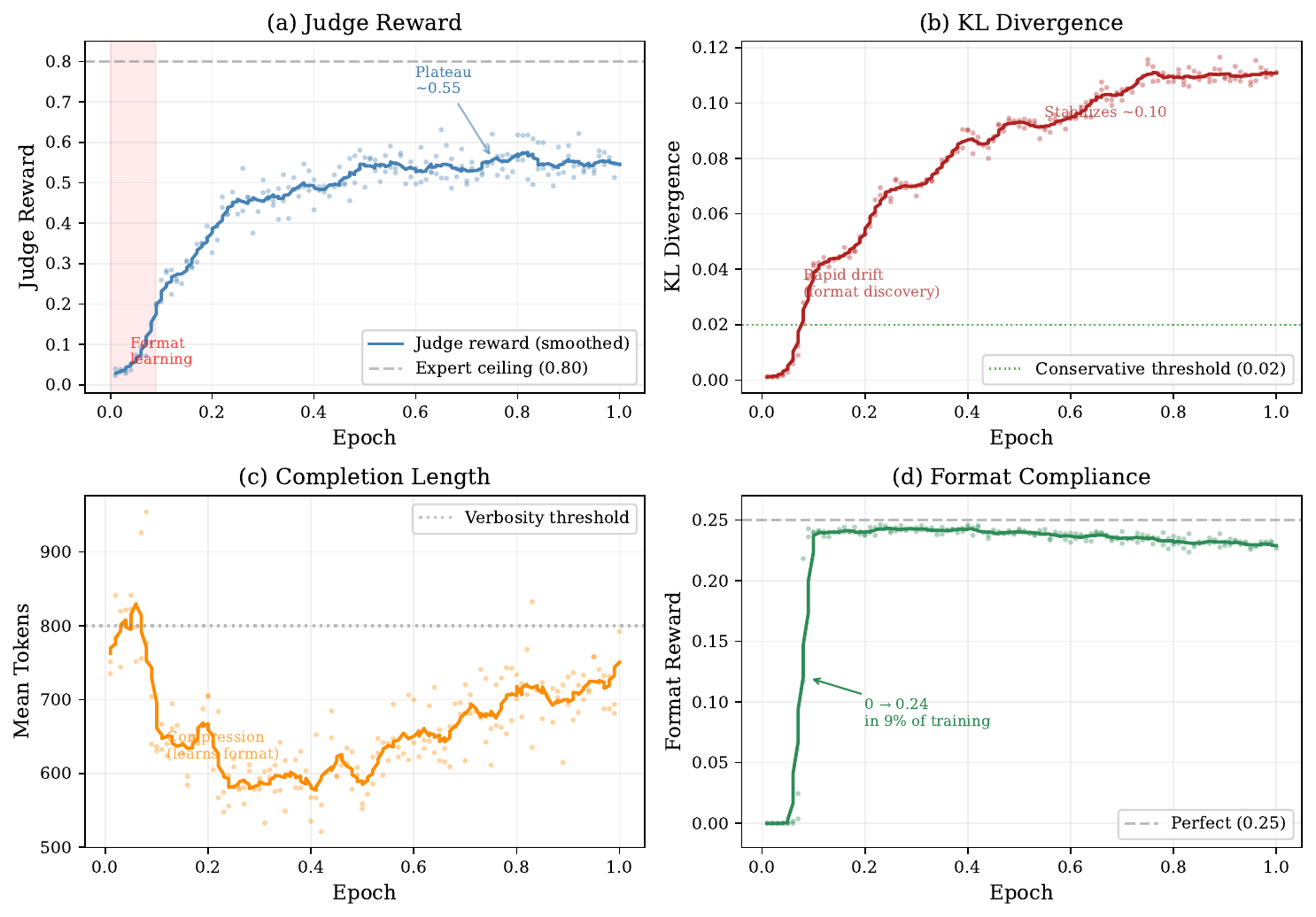}
\caption{Training dynamics over one epoch of GRPO on 9{,}400 trajectories.
(a)~Judge reward rises through format discovery (shaded), content learning, and
plateau. (b)~KL stabilizes at ${\sim}0.10$, above conventional thresholds but
non-pathological. (c)~Completion length compresses once format is learned.
(d)~Format compliance is acquired within 9\% of training.}
\label{fig:dynamics}
\end{figure}

Figure~\ref{fig:dynamics} plots all four monitored metrics over the run.

\paragraph{Phase 1, format discovery (epochs 0--0.09).} Format compliance
rises from 0.0 to near-saturation while judge reward remains near zero.
Completion length is high and variable ($>$800 tokens) as the model explores
the output space before converging on the rewarded structure. Practitioners
should not interpret the initial KL spike as instability: when the reference
policy genuinely cannot produce the target format, drift \emph{is} the
learning. The diagnostic signature is format reward rising while judge reward
stays flat. If both remain flat, either the format reward signal is too weak or
the format specification is too complex to discover through exploration.

\paragraph{Phase 2, content learning (epochs 0.10--0.50).} Judge reward climbs
from 0.20 to 0.55 shaped (0.52 to 0.73 raw). Completion length compresses to
550--650 tokens as the model allocates tokens to content rather than format
exploration. KL continues rising but at a decelerating rate, reaching
approximately 0.08. This phase is where training-data diversity has its primary
effect: each unique pattern contributes to the reward gradient while repeated
patterns contribute diminishing signal. Doubling unique patterns from 2{,}030
to 4{,}700 produced a 73\% improvement in judge reward, while additional epochs
over the same patterns produced negligible gains.

\paragraph{Phase 3, plateau (epochs 0.50--1.0).} Reward holds at approximately
0.55 shaped (0.73 raw, 91\% of the expert ceiling), KL stabilizes near 0.10,
and format compliance holds at 0.23--0.24. Completion length drifts upward to
650--750 tokens without the runaway growth characteristic of verbosity reward
hacking. Per-example analysis is strongly bimodal: $\geq$0.7 on 68\% of
examples, $\leq$0.2 on 14\%. The ceiling is driven by coverage gaps rather than
capacity limits.

\paragraph{Stopping criterion.} We recommend halting when reward improvement
falls below 0.02 over 0.2 epochs with KL variance under 10\% and length
variance under 15\%. Continuing past this point risks reward hacking without
improving deployment quality. The correct response to a plateau of this shape
is more data, not more epochs.

\section{Failure taxonomy and score distribution}
\label{app:failures}

\begin{figure}[h]
\centering
\includegraphics[width=0.95\textwidth]{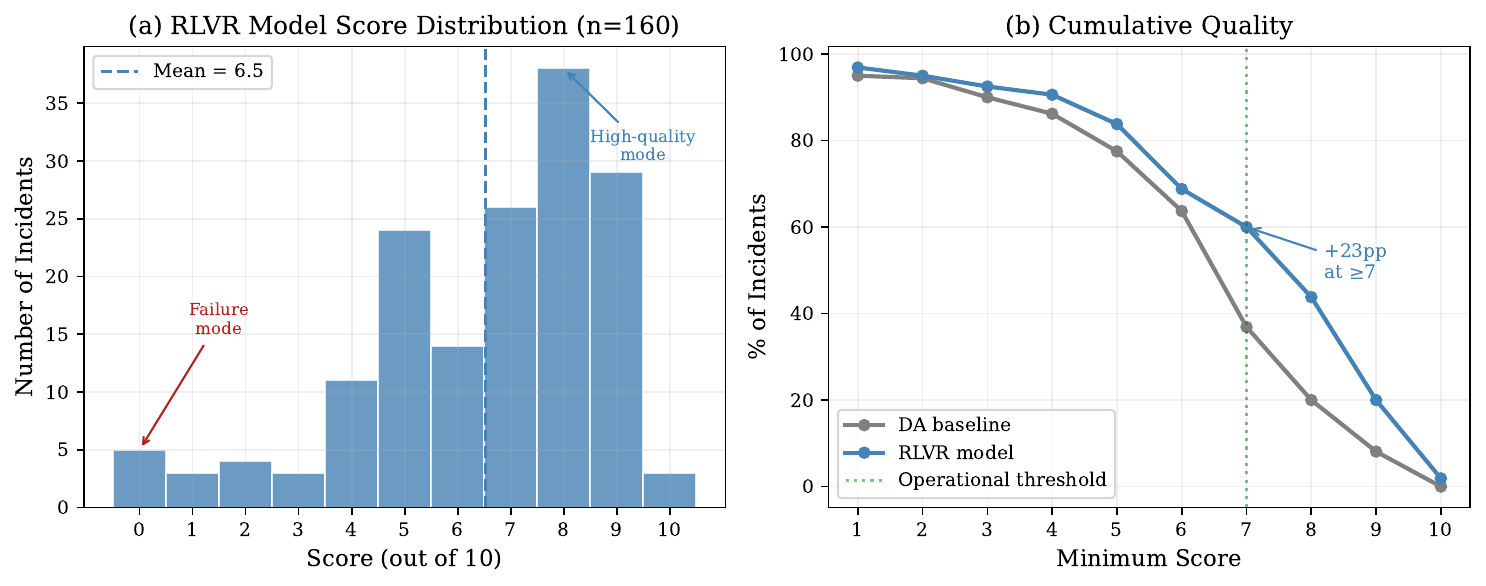}
\caption{Production evaluation on 160 paired incidents. (a)~The RLVR score
distribution is bimodal --- a mode at 8 and a failure tail at 0--3 --- which
the mean obscures. (b)~The advantage over the baseline grows with threshold
stringency: $+23$pp at the $\geq$7 bar and $+24$pp at $\geq$8.}
\label{fig:eval}
\end{figure}

Figure~\ref{fig:eval} shows the score distribution and the threshold curve
behind the headline numbers of \S\ref{sec:eval}. The trained model scores below
7 on 40\% of production incidents, and we classify these failures as follows.

\begin{enumerate}\itemsep2pt
\item \textbf{Multi-system cascading failures (42\%).} Incidents spanning
multiple infrastructure layers, where the causal chain exceeds what any single
training trajectory demonstrates. The model investigates one layer correctly
but does not trace cross-layer causation.
\item \textbf{Training distribution gaps (27\%).} Incident formats or alarm
types absent from training data, producing generic or malformed plans.
Addressable with targeted data augmentation.
\item \textbf{Monitor-and-wait incidents (9\%).} Cases where the correct action
is inaction --- transient alarms, false positives. No reward dimension credits
correctly declining to investigate, so the model always produces an
investigation plan.
\item \textbf{Missing organizational context (6\%).} Resolution requires
knowledge absent from the incident description: ongoing maintenance windows,
known degraded states, prior coordination.
\end{enumerate}

Post-deployment failure analysis should distinguish model limitations
(addressable through training), task limitations (inherent ambiguity in the
input), and reward-design limitations (correct behaviour the reward does not
credit). The third category --- here, correctly doing nothing --- is a
systematic blind spot of reward functions designed around positive action.

\section{Ablation controls and secondary axes}
\label{app:ablation}

\paragraph{Pipeline equivalence.} Telemetry agents, their tools, and the
synthesis stage are identical across the two configurations. We verified this
by diffing every agent's declared tool inventory between runs and excluding
domains in which those inventories differed, so that the comparison varies
planning alone.

\paragraph{Verdict computation.} The head-to-head verdict is recomputed
deterministically from the per-axis judgements rather than taken from the
judge's stated overall preference, and reported ties are derived from per-axis
agreement rather than from an expressed indifference. A provenance-blinded
second judge reproduced the ordering with substantial agreement
($\kappa = 0.672$).

\paragraph{Secondary axes.} Under stratification the frontier planner retains
advantages on two secondary axes: surfacing the artifact that justified closure
($p = 0.0019$) and evidential grounding ($p = 0.0034$). Both are capabilities
directly supported by access to operational runbooks and the systems knowledge
base, which is consistent with the entity-resolution account in
\S\ref{sec:ablation} rather than with a general reasoning deficit.

\paragraph{Residual stratum.} An 11\% residual class of records does not
conform to either scope category and is omitted from Table~\ref{tab:scope}.

\section{When this method transfers}
\label{app:transfer}

Four conditions appear necessary for a domain to support this approach. First,
expert trajectories must be reconstructable from historical resolved cases;
without them there is nothing to ground the reward against. Second, failure
modes must be identifiable clearly enough to separate wrong approaches from
merely suboptimal ones --- a reward that cannot make that distinction collapses
into a style score. Third, quality must decompose into independently scorable
criteria. Fourth, the domain must tolerate multiple valid solution paths, since
otherwise binary verification is available and simpler.

Three domains satisfy all four. Medical triage admits multiple valid
examination orders, has mandatory differential checkpoints, and has hard
contraindications that function much like our safety rules. DevOps incident
response has substitutable observability queries and mandatory escalation
conditions. Legal compliance review has flexible evidence ordering with
mandatory statutory considerations. In each case the binding constraint is
likely the first condition: reference trajectory reconstruction required a
frontier-model agent with system access plus expert review, and is the most
expensive part of the pipeline to reproduce.

\section{Positioning against concurrent work}
\label{app:positioning}

Table~\ref{tab:positioning} states our position against the three primary
concurrent works on RLVR beyond binary verification. The reward-design row is
where we are closest to prior work; the two evaluation rows are where we differ
most. We want to be explicit about the implication: the soft-verifiable framing
is not ours to claim. Rubrics as Rewards, Soft-SVeRL, and Crossing the Reward
Bridge establish that RLVR extends beyond binary verification. What we add is
evidence that it survives deployment, and a training-dynamics finding --- the
stable high-KL operating point of \S\ref{sec:dynamics} --- that benchmark
evaluation structurally cannot produce.

\begin{table}[h]
\centering\footnotesize
\caption{Positioning against the primary concurrent RLVR-beyond-binary
literature. Bold entries mark properties unique to this work.}
\label{tab:positioning}
\begin{tabular}{@{}p{1.85cm}p{2.9cm}p{2.35cm}p{2.35cm}p{2.35cm}@{}}
\toprule
Dimension & This work & Rubrics as Rewards & Soft-SVeRL & Crossing the Bridge \\
\midrule
Evaluation setting & \textbf{Production, 160 paired incidents} & Benchmark QA (medical, science) & Instruction-following benchmarks & 5 academic domain datasets \\
Task type & \textbf{Multi-step agentic planning} & Single-turn QA & Single-turn instruction following & Single-turn QA \\
Model size & 8B (Qwen3-8B) & Multiple sizes & Multiple sizes & Multiple sizes \\
Reward design & Reference-grounded 7-dimension judge & Domain-generic rubrics & Atomic requirement checklists & Learned cross-domain verifiers \\
Production validation & \textbf{Yes, live workflow} & No & No & No \\
Agentic planning & \textbf{Yes, structured trajectory} & No & No & No \\
Retrieval-free generalization & \textbf{Yes, 561-incident temporal holdout} & Not reported & Not reported & Not reported \\
KL drift analysis & \textbf{Yes, stable high-KL operating point} & Not reported & Documented; stabilization proposed & Not reported \\
\bottomrule
\end{tabular}
\end{table}

\end{document}